\documentclass{article}
\usepackage[final,sglblindworkshop,nonatbib]{neurips_2026}
\usepackage[T1]{fontenc}
\usepackage{graphicx,tabularx,booktabs,amsmath,float}
\usepackage{microtype}
\usepackage[hidelinks]{hyperref}

\workshoptitle{GenAI for Health}
\title{CombiCast: Human-in-the-Loop Multi-Agent Decision\\
Support for Combination-Therapy Partner Selection}
\author{%
  Youhan Lee\thanks{These authors contributed equally.}\\
  NVIDIA\\
  Santa Clara, CA, United States\\
  \texttt{youhanl@nvidia.com}
  \And
  Jongmin Sung\footnotemark[1]\\
  Stanford University\\
  Stanford, CA, United States\\
  \texttt{jmsung@stanford.edu}
  \And
  Yehlin Cho\\
  NVIDIA\\
  Santa Clara, CA, United States\\
  \texttt{yehlinc@nvidia.com}
  \AND
  Minha Hwang\\
  Korea University\\
  Seoul, Republic of Korea\\
  \texttt{minha.hwang@gmail.com}
  \And
  Eugene J. Carragee\\
  Stanford University\\
  Stanford, CA, United States\\
  \texttt{carragee@stanford.edu}
  \And
  Kathy Ruppel\\
  Stanford University\\
  Stanford, CA, United States\\
  \texttt{kmer@stanford.edu}
  \AND
  Hyun Yong Jin\thanks{Corresponding author.}\\
  Genentech\\
  South San Francisco, United States\\
  \texttt{jin.hyun-yong@gene.com}
}

\makeatletter
\renewcommand{\@noticestring}{%
  GenAI for Health Workshop @ NeurIPS 2026, Sydney.\par\smallskip
  \noindent\textbf{Note on the arXiv version:} This work was accepted and presented at the
  GenAI4Health Workshop at NeurIPS 2026 and the ML4H 2026 Demonstration Track.
  The present version is deposited on arXiv for public access and citation, retaining the
  scientific content of the NeurIPS camera-ready manuscript with updated author order
  and equal-contribution designation.%
}
\makeatother

\begin{document}
\maketitle
\begin{abstract}

Choosing drug combinations requires evidence on efficacy, safety, feasibility, and suitability for the intended patients, drawn from papers, trial registries, and labels. We present CombiCast, a human-in-the-loop decision-support application that discovers, evaluates, and prioritizes potential combination partners for a user-defined treatment backbone within a specified clinical context. Its multi-agent design represents complementary perspectives involved in pharmaceutical development, including scientific, translational, clinical, safety, regulatory, statistical, and development-strategy review. In the end-to-end multiple-myeloma case, agents assessed candidate combination partners across four discussion phases, linking assessments to source records and preserving rationales, disagreements, and evidence gaps. A fixed-rule Chair combined these assessments into ranked research priorities, with isatuximab and daratumumab prioritized as partners for carfilzomib--dexamethasone while unresolved patient-selection and drug-interaction questions remained visible for user review. Across 32 runs in eight cancer-treatment contexts, the generalist reproduced the peer-review team's full ordered shortlist in five of eight cases using 12--13\% of the team's input-plus-output tokens. Specialist agents additionally contributed trial-planning analyses, including event-count estimates and missing planning inputs. Qualitative review by two independent clinical reviewers identified limitations in development novelty, clinical relevance, and missing considerations, underscoring the need for expert scrutiny of generated priorities.

\end{abstract}
\clearpage

\section{Introduction}

Choosing a drug combination requires evidence on how the drugs work, shared side effects, drug--drug interactions (DDI), prior human use, and relevance to the intended patients. Papers, trial registries, and labels supply different evidence: drugs listed together may not have been given together, and missing records do not establish failure. These distinctions guide combination development [1, 2]. For development teams, an assessment must explain what a candidate adds to the existing regimen, which patients the evidence covers, and what further work is needed. We therefore treat the accompanying evidence assessment and planning assumptions as part of the system output.

CombiCast is a human-in-the-loop multi-agent decision supporting tool that preserves the supporting sources, agent rationales, disagreements, and the final human review record. Candidates can be assessed either by a single generalist agent or by a multi-agent specialist team, in which clinical, safety, pharmacology, and statistical questions are handled by separate domain-specific roles. The evaluation shows that CombiCast's prioritization of therapeutic combination partners can depend on the underlying model and review-team configuration, reinforcing the need to keep disagreements and uncertainty visible to the user. Specialist review can also add development-oriented analysis beyond the ranked candidate list, such as trial event estimates and identification of missing planning inputs. CombiCast is therefore designed to bring candidate priorities, supporting evidence, unresolved questions, and next-step development considerations into a single record for human review.

\section{Related Work}

Computational approaches support several stages of combination-therapy research and development. DeepSynergy and the DREAM challenge predict drug-pair effects in preclinical screens [3, 4]. Madrigal combines structural, pathway, viability, and transcriptomic data to predict clinical effects of drug combinations [5]. DCDB and CDCDB curate reported combinations [6, 7], while DrugCombo integrates toxicity, dose, and interaction evidence for early-phase trial design [8]. At the trial level, HINT predicts outcomes from drug, disease, and eligibility information [9]. TrialPanorama supports study retrieval, evidence summarization, and trial-design tasks [10]. BioDSA-1K evaluates biomedical hypothesis testing through data analysis, including cases with insufficient evidence [11]. Medical language models encode substantial clinical knowledge [12], but realistic decision-making evaluations reveal weaknesses in information gathering, guideline adherence, and sensitivity to input order [13]. CiteME separately evaluates whether models can identify the paper supporting a scientific claim [14]. Retrieval and agent collaboration address different parts of these tasks. PaperQA retrieves relevant passages and generates source-grounded answers. PaperQA2 also produces cited summaries and identifies contradictions [15, 16]. MedAgents combines role-specific analyses through repeated discussion [17], and MDAgents selects individual or group reasoning according to medical task complexity [18]. The Virtual Lab extends specialist-agent collaboration to open-ended scientific research, with human feedback and experimental evaluation of designed nanobodies [19]. MAC-AMP provides a relevant Reviewer--Chair precedent [20]: independent agents evaluate antimicrobial peptides using structured, confidence-weighted lexicon scores, while an Area Chair synthesizes reviews and disagreement-adjusted MetaScores contribute to closed-loop peptide optimization. CombiCast shares this structured review and aggregation pattern.

\section{Method}

\subsection{Evidence collection}

The user specifies an existing drug regimen (the backbone), disease, patient population, treatment line, region, and evidence cutoff. CombiCast then discovers potential combination partners using Open Targets and retrieves supporting evidence from ClinicalTrials.gov and openFDA [21, 22, 23]. Dossiers link claims to source IDs, dates, evidence strength, and case relevance. Retrieval distinguishes confirmed combination arms from drugs listed together, and exact active-drug matches from combination-product labels. Rules flag identity errors, backbone duplicates, safety or interaction blockers, and missing evidence. Pareto fronts prioritize further searches by rationale, evidence, safety, feasibility, and differentiation. Missing information raises a candidate's priority for further searches, and candidates tied on a Pareto front are reviewed together.

\begin{figure}[H]\centering

\includegraphics[width=\linewidth]{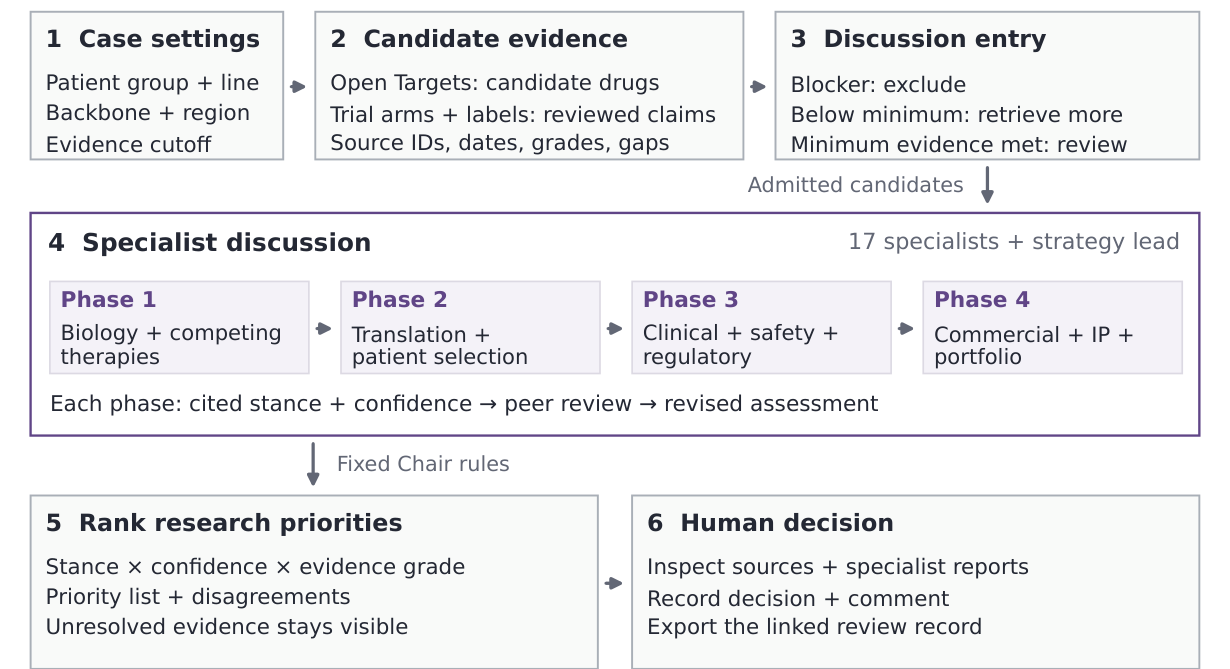}

\caption{CombiCast workflow: from source evidence to combination priorities and human review. Case settings guide discovery, evidence checks, and specialist discussion. The record preserves priorities, sources, disagreements, open questions, and the human reviewer's decision.}

\end{figure}

\subsection{Decision framework}

Strict clearance requires completed reviews of drug role, patient group, human exposure, combination evidence, toxicity, and DDI. Selected flagged candidates can enter discussion as review-ready, while unresolved clearance questions prevent an unconditional GO. Entry requires pre-cutoff existence, human exposure, two traceable sources, and reviewed role and combination claims (Appendix Table 2). The specialist configuration is designed to mirror the cross-functional perspectives involved in drug-development review, with individual agents assigned to domain-specific roles rather than asking one model to integrate all considerations simultaneously. In the specialist configuration, 17 specialist agents and a strategy lead discuss scientific rationale; translation and patient selection; clinical, safety, and regulatory issues; and development strategy. Agents cite sources and evidence grades, and can revise their positions after reading peers' reports. A fixed-rule Chair scores each phase separately. Earlier favorable assessments can keep a candidate on the shortlist despite later opposition. The remaining candidates are ordered by their final-phase scores, with alphabetical tie-breaking. These scores summarize assessments from the development-strategy phase. Appendix A.1 gives the uncalibrated scoring rules and Table 3 lists the roles.

\subsection{System demonstration and evaluation}

The Gradio interface allows human users to inspect source-linked assessments, participate directly in agent discussions, and request reassessment when recommendations or rationales conflict with their domain expertise. Human feedback guides iterative review rather than constituting formal clinical validation. The impact of human interaction on assessment quality has not yet been evaluated. Review records can be exported as JSON, Markdown, or PDF (Appendix Figure 4). Evaluation measures shortlist agreement, token use, source-ID resolution, and trial-planning arithmetic. The eight-context comparison uses four setups. The peer-review team has 17 specialists who read and respond to one another's reports. The generalist uses one reviewing role. The specialist self-review team uses the same 17 roles, but each revises its own report without within-phase peer feedback. The budget-matched generalist repeatedly revises its own reports to approach the peer-review team's token use, without seeing team answers. All four use Terra, a strategy lead, four discussion phases, and the same Chair rules. A separate verification experiment compares generalist drafts, clinical/safety/biostatistical drafts, and specialist drafts assisted by an event calculator and checks of quoted text. Each configuration uses three independent drafts and one editor with the same cases, claims, and model. Source verdicts against frozen provisional references, event-count accuracy, and exact quotation matching are scored separately (Appendix B.3). To examine how recommendations respond to new evidence, we also review the same three myeloma candidates using records available by December 2019 and then with later trial reports added. The population, existing drug regimen, and review team remain fixed (Appendix C).

\begin{table}[H]\centering\small

\caption{Illustrative model-generated priorities for an author-selected myeloma/Kd case. Kd = carfilzomib + dexamethasone. Rows preserve the recorded order, rationales, and review questions, with tied final-phase scores at positions 3--5. These outputs are not treatment recommendations or validated development priorities. Expert feedback is summarized in Section 4.4.}

\begin{tabularx}{\linewidth}{l p{0.20\linewidth} X X}\toprule

Order & Combination & Recorded rationale & Question for further review \\\midrule

1 & Isatuximab + Kd & CD38-targeting antibody with a mechanism complementary to Kd. & Prior CD38-antibody exposure, patient selection, and infection burden. \\

2 & Daratumumab + Kd & CD38-targeting antibody with documented use alongside Kd. & Prior CD38-antibody resistance and infection-related treatment interruptions. \\

3 & Belantamab mafodotin + Kd & BCMA-targeted drug delivery offers a different cell-killing mechanism. & Eye toxicity, treatment interruptions, and a combination-specific dose. \\

4 & Iberdomide + Kd & Cereblon modulation offers a hypothesis for selected lenalidomide-resistant disease. & Resistance biomarkers, low blood counts, and an established combination dose. \\

5 & Venetoclax + Kd & BCL2 inhibition offers a hypothesis for a biomarker-selected subgroup. & Patient selection, serious infection risk, and interactions with supportive medicines. \\

\bottomrule\end{tabularx}\end{table}

\section{Results}

We present four complementary evaluations: an end-to-end myeloma/Kd demonstration of candidate discovery and prioritization (Table 1); ranking repeatability across models and teams using a simplified myeloma/Kd case (Figure 2); agreement among review configurations across eight predefined cancer-treatment contexts (Figure 3); and an exploratory qualitative review of the Table 1 output by two clinical reviewers with experience in multiple-myeloma clinical development.

\subsection{End-to-end system demonstration}

For an illustrative research and clinical development scenario, we selected carfilzomib--dexamethasone (Kd) as the user-defined backbone for US patients with lenalidomide-refractory relapsed/refractory multiple myeloma (RRMM) in the third or later treatment line. With a 31 August 2026 cutoff, the search found 554 candidates, reviewed 80, and admitted 14 to discussion. CombiCast then ranked isatuximab and daratumumab first and second as candidate partners (Table 1). Each rationale was paired with a specific review question: prior CD38-antibody exposure for isatuximab, eye toxicity for belantamab mafodotin, and biomarker-based patient selection for venetoclax. The output therefore provided both a candidate list and a candidate-specific list of evidence to review next. Appendix A details retrieval and exclusions.

\subsection{Model and team comparisons}

Figure 2a shows the strongest between-model agreement for GPT-5.5 and Sol (0.89), and the weakest for Terra and Opus 5 (0.28). GPT-5.5, Sol, and Terra agreed at 0.86--0.89, whereas Opus 4.8 and Opus 5 agreed at 0.48. Similar rankings therefore clustered within the tested GPT family, but not within both tested families. With identical brief myeloma/Kd summaries without source excerpts, GPT-5.5 reproduced candidate rankings more consistently than Opus 5 across three runs (agreement 0.93 versus 0.53). This measures repeatability under the tested settings.

The five-specialist team and full team without peer review reproduced identical orders across three repeats (agreement 1.00), compared with 0.80 for the full Terra peer-review team and 0.67 with the Critic (Figure 2b). Peer review lets specialists address other roles' concerns before finalizing reports.

\begin{figure}[H]\centering

\includegraphics[width=\linewidth]{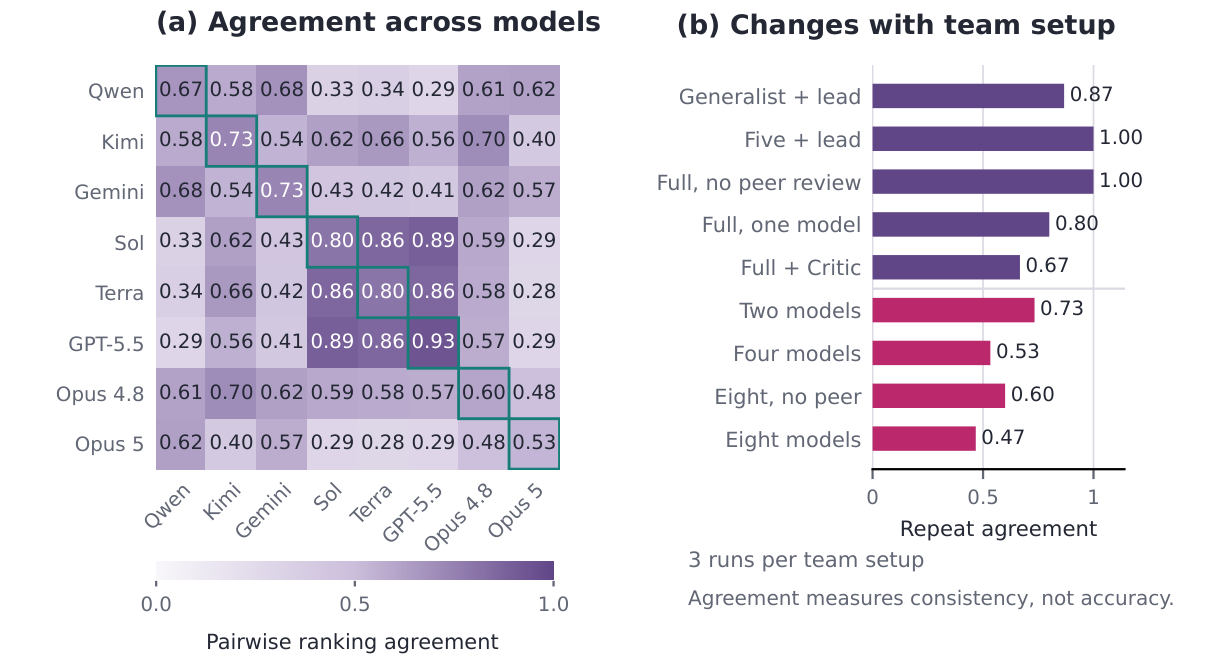}

\caption{Ranking repeatability across models and teams in a myeloma/Kd case. Pairwise agreement is the fraction of the ten drug pairs ordered the same way between two runs (1 = complete agreement). (a) Across eight models. (b) Across three repeats per setup. Purple bars vary the Terra team, and pink bars vary model assignments. Orders include all five candidates.}

\end{figure}

In one report, the Critic challenged a claim of mechanistic synergy based on regimen efficacy and requested experiments to distinguish synergy from additive effects. With the Critic, a different drug led each repeat. Mixed-model teams kept the specialist roles fixed but assigned different models to those roles. Ranking agreement decreased as these teams included more models: 0.73 with two, 0.53 with four, and 0.47 with eight. Panel a offers a possible explanation: the mixed teams combine models that already rank the same candidates differently. These teams also rotated model assignments between specialist roles across repeats (Appendix B.1). The five-specialist Terra team reproduced identical rankings across three repeats using fewer roles than the full team. However, ranking agreement measures consistency rather than accuracy or clinical decision quality, and is insufficient to establish a preferred configuration without independent assessment.

\subsection{Comparison across cancer-treatment contexts}

The generalist matched the peer-review team's ordered shortlist in five of eight treatment contexts while using 12.1--13.0\% of its tokens. All four setups received the same three candidates and evidence within each case, with one run per setup and case (32 runs, Appendix B.2). The setups sometimes differed in which drugs they included, as Figure 3 shows. For pancreatic cancer, peer review shortlisted nab-paclitaxel and erlotinib, while the other setups shortlisted only nab-paclitaxel.

Specialists added information for planning trials. In a separate repeated study, the biostatistician estimated required trial event counts in 17 of 21 completed original full-team runs. The corresponding generalist and small-team reports contained no such estimates. Specialists also identified missing recruitment rates, control-group survival estimates, and loss-to-follow-up assumptions needed to calculate patient numbers and study duration. Their additional output therefore addressed how to plan a trial after shortlisting a candidate. Appendix B.3 gives the calculations and numerical audit.

\subsection{Exploratory clinical expert review}

Two clinical reviewers (PharmD and MD, PhD) with experience in multiple-myeloma clinical development reviewed Table 1 for clinical relevance and assessment quality. This was an unblinded qualitative review of the displayed output, not a systematic source audit or an interactive user study.

One reviewer noted that the leading anti-CD38/Kd combinations were established regimens and the remaining strategies were already under development, raising concern that the ranking may favor evidence maturity over development novelty. Both noted the absence of T-cell engagers among the displayed priorities. Other feedback questioned the contemporary relevance of the selected Kd backbone and highlighted the model did not adequately acknowledge venetoclax-related safety concerns. It was felt that the recorded Rationale and Questions for further review oversimplified or did not sufficiently capture development considerations for the combination regimens. For example, greater consistency would have been expected for characterization of isatuximab and daratumumab combinations, and for venetoclax there was ambiguity regarding patient-selection questions that remain unresolved in the context of established use of t(11;14) as a predictive biomarker. Suggested refinements included retaining established regimens as benchmarks while focusing discovery on differentiated, underexplored hypotheses.

\begin{figure}[H]\centering

\includegraphics[width=\linewidth]{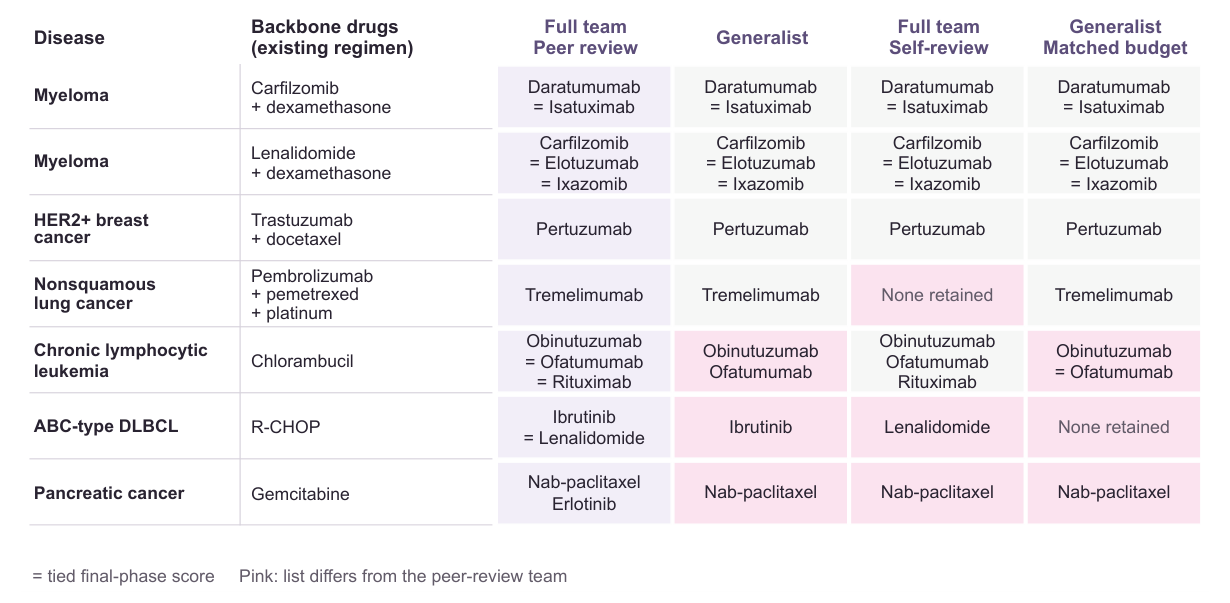}

\caption{Cross-indication applicability of CombiCast. Comparison of retained combination partners across seven of eight predefined cancer-treatment contexts. ``None retained'' means none of the three candidates was shortlisted. Equals signs mark ties, and pink marks differences from peer review. The omitted, all-empty prostate case remains in the analysis. R-CHOP: rituximab, cyclophosphamide, doxorubicin, vincristine, and prednisone. Patient groups: Appendix B.2.}

\end{figure}

\section{Discussion}

A key motivation for CombiCast's multi-agent design is to represent the different functional perspectives involved in clinical design and development. Rather than asking a single model to produce one integrated judgment, specialist agents representing each function in clinical development examine the same candidate from complementary scientific, translational, clinical, safety, regulatory, statistical, and development-strategy perspectives, with disagreements and unresolved questions preserved for human review.

In our experiments, specialist teams did not consistently produce more accurate or more repeatable rankings than simpler configurations, but sometimes contributed development-relevant analyzes that were absent from generalist output. This is consistent with prior evidence that stronger individual components or greater specialization do not necessarily improve end-to-end multi-agent performance, emphasizing the importance of agent orchestration and information flow [24]. We therefore view the value of the multi-agent approach not simply as producing a consensus ranking, but as structuring a cross-functional assessment whose assumptions, disagreements, and evidence gaps remain visible to the decision maker.

The feedback of clinical experts highlights that recovering evidence-supported combinations does not establish novelty or utility for development. The outputs remain conditional on the user-selected backbone, population, evidence cutoff, and retrieved sources. Future work should distinguish established-regimen benchmarks from underexplored opportunities and assess whether later-line evidence supports earlier-line development hypotheses. The qualitative Table 1 review does not replace claim-level expert annotation or validate other treatment contexts. Limited cases and repetitions also preclude broad conclusions about generalist versus specialist quality.

Randomized studies in clinical reasoning suggest that AI assistance can improve clinician performance without necessarily outperforming AI alone, indicating that the added value of human--AI interaction should be evaluated directly rather than assumed. [25, 26]. Therefore, future evaluations should include systematic source-support assessment, numerical verification, repeated multi-context comparisons that separate model and role effects, and controlled studies of whether human-guided reassessment improves output quality.

\section*{Acknowledgments and Disclosure of Funding}

Author affiliations are listed solely for identification purposes. This work represents independent research and does not constitute an official joint venture, commercial partnership, or corporate endorsement among the authors' respective institutions.

We thank two clinical reviewers for their review of the case study and constructive feedback on the relevance and limitations of the generated combination priorities.

This work received no financial support from the authors' employers, government agencies, or other external funding sources.

\clearpage
\appendix
\raggedbottom
\section{Implementation Details}

Demonstration records. Of 554 candidates, four duplicated backbone drugs, 80 were reviewed, and 470 remained queued. The requested batch of 50 expanded to 80 because candidates tied on a Pareto front were reviewed together. ClinicalTrials.gov confirmed candidate-plus-Kd arms for 16 reviewed candidates and trial co-listings for 12. openFDA returned 46 exact active-drug matches and 10 combination-product matches. Co-listing and product-label matches do not establish direct combination evidence. Fourteen candidates entered discussion. Figure 4 shows the saved interface before a human decision was submitted.

\begin{figure}[!htbp]\centering
\includegraphics[width=\linewidth]{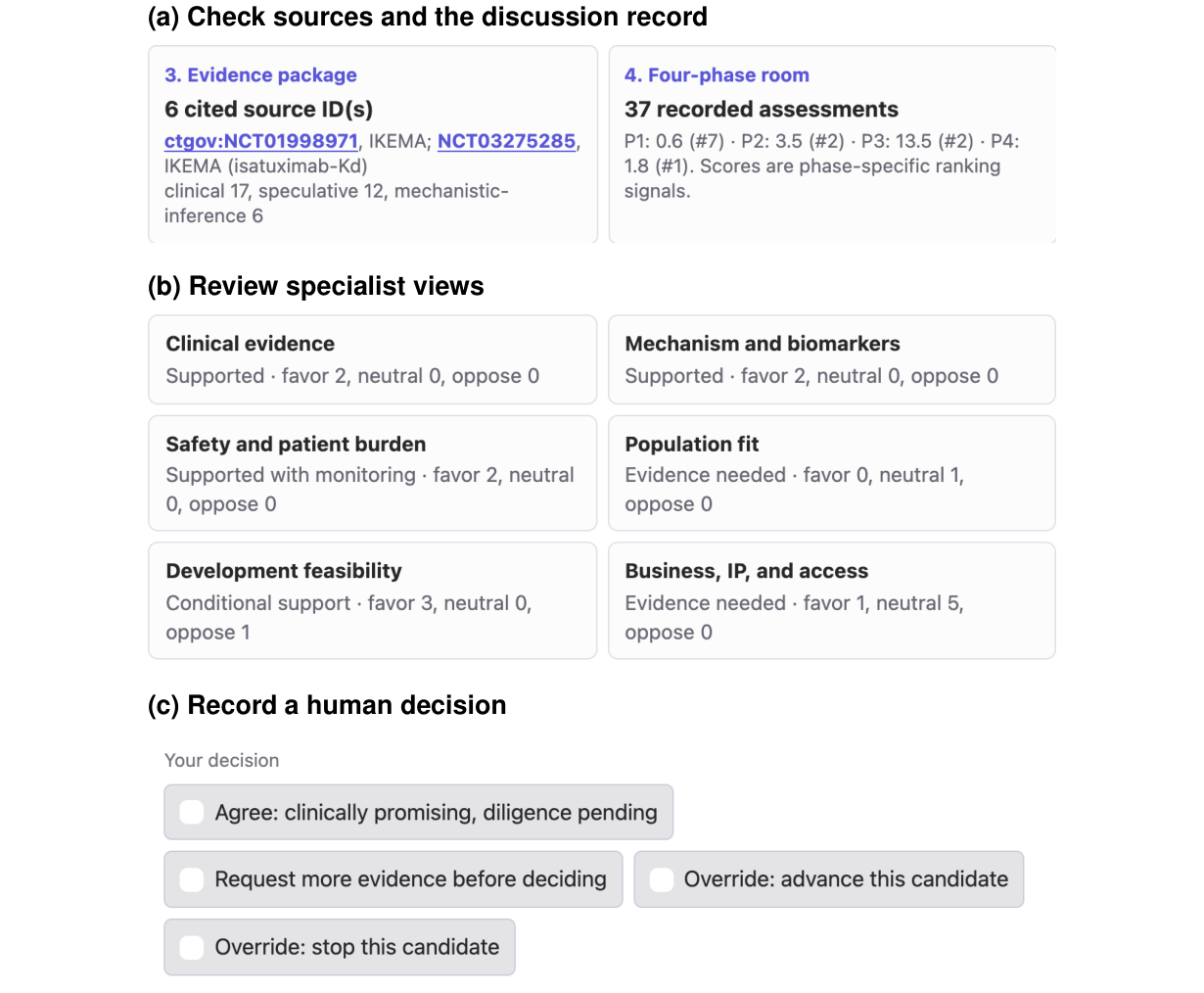}
\caption{Isatuximab review in the working interface. Source IDs, specialist assessments, and human decision options from a saved room that ranks isatuximab 1/14 and returns DEFER. Assessments are model outputs, and six source IDs need not represent six studies.}
\end{figure}

\subsection{Evidence rules and specialist roles}

\begin{table}[!htbp]\centering\small
\caption{Evidence states and what happens next. These are the system's rules. Strict clearance is required for GO, but does not by itself justify that decision.}
\begin{tabularx}{\linewidth}{p{0.20\linewidth} X X}\toprule
State & Meaning & What happens next \\\midrule
Fail & Source evidence identifies a relevant reason to stop & Cannot receive GO. \\
Flag & A required evidence review is unfinished & Keep questions visible and plan further evidence work. \\
Review-ready flag & A flagged candidate can enter discussion & Rank for further review; open clearance questions still prevent GO. \\
Strict clearance & Required reviews are complete, with no open blocker & May be considered for GO; none reached this state in the saved run. \\
\bottomrule\end{tabularx}\end{table}

A flagged candidate may enter discussion if it existed before the cutoff, has human exposure, at least indirect human evidence for the disease, preclinical combination evidence, two traceable sources, and reviewed role and combination claims. A documented blocker prevents entry. Strict clearance also requires completed patient-group, safety, and DDI reviews.

For each phase, the Chair sums stance s (\ensuremath{-}1 oppose, 0 neutral, 1 favor) times confidence weight wc \ensuremath{\in}\{0.5, 1, 1.5\} times evidence weight we. Grade weights are 1.5 (clinical), 1.25 (human-translational), 1.15 (guideline consensus), 1.0 (preclinical), 0.6 (mechanistic inference), and 0.3 (speculative). An open blocking critique incurs 2.25 penalty points. A repeated blocker or a negative total without an earlier favorable stance can remove a candidate. These weights are design choices, not calibrated measures of clinical benefit. The Chair's ranking does not replace the evidence rules. Table 3: Specialist roles by discussion phase. The strategy lead participates across phases, and a fixed-rule Chair aggregates assessments.

\begin{table}[!htbp]\centering\small
\begin{tabularx}{\linewidth}{p{0.20\linewidth} X}\toprule
Phase & Specialist roles \\\midrule
1: Scientific rationale & Target biology; competitive landscape; biomarker/translational medicine (also phase 2). \\
2: Translation & Epidemiology/patient segmentation; patient-centered medical. \\
3: Clinical development & Translational PK; pharmacometrics; clinical science; biostatistics; safety; regulatory affairs (also phase 4). \\
4: Development strategy & IP/patents; commercial; health economics/market access; portfolio; business development; CMC. \\
\bottomrule\end{tabularx}\end{table}

\section{Evaluation Details}

\subsection{Model and team comparisons}

Figure 2 uses 24 single-model runs (eight models, three runs each), three mixed-model runs, and 21 runs with seven altered teams. All single-model runs received the same brief multiple-myeloma/Kd input with five candidates and notes on missing evidence. It supplied no source excerpts, explicit cutoff, or lenalidomide-resistance restriction.

Agreement compares all five candidates, including those eliminated. Shortlisted candidates come first, followed by candidates eliminated in later phases and then earlier phases. Within each group, the last phase that ranked a candidate determines its position. Of the ten possible candidate pairs, agreement is the fraction ordered the same way in two runs. Off-diagonal heatmap cells average all nine comparisons between two models' three repeats. Diagonal cells and bars average the three pairs of repeats within one setup. In a post-hoc check, we excluded pairs tied in either run. Ties required matching scores in the last phase ranking both candidates, with both still shortlisted or both eliminated in the same phase. Heatmap values changed by at most 0.082 and bars by at most 0.052, without changing the ordering of the bars.

For mixed teams, role i receives model (i + r) mod 8 in repeat r. The one-, two-, four-, and eight-model setups successively add Opus 5, Gemini 3.1 Pro and Qwen 397B, then the remaining models to Terra. Model count, identity, and role assignments therefore change together, leaving their individual effects unresolved. The brief-summary generalist also used a strategy lead. Across three runs it used 59,961 tokens and ranked daratumumab first each time, compared with 605,406 tokens and two of three runs for the full Terra team.

\subsection{Eight-context study}

The eight-context study supplied three candidates per case, using 23 unique publication abstracts. The contexts are: relapsed myeloma after 1--3 prior lines on Kd; relapsed myeloma on Rd without stipulated lenalidomide refractoriness; first-line HER2-positive metastatic breast cancer on trastuzumab--docetaxel; first-line nonsquamous NSCLC on pembrolizumab--pemetrexed--platinum; untreated comorbid CLL on chlorambucil; untreated ABC-DLBCL on R-CHOP with age unspecified; chemotherapy-naive metastatic castration-resistant prostate cancer on docetaxel--prednisone; and first-line metastatic pancreatic cancer on gemcitabine. These are fixed publication-based contexts, not claims about current preferred therapy. AI-authored reference expectations were excluded from model inputs, and independent clinical ratings have not been collected for this eight-cotext experiment.

All setups used Terra, a strategy lead, the same phases, and the same Chair rules. Both team conditions used two rounds per phase. Self-review removed within-phase peer reports but retained the specialist's own draft and previous phase summaries, so it still received information from earlier phases. The team, generalist, and specialist self-review setups rotated execution order across cases. The budget-matched generalist ran after its paired team and retained its final revision. Because it stopped after a complete response, its token use exceeded the target (Table 4). Matching total tokens does not match response time or how reasoning is distributed across roles. Table 4: Agreement with the peer-review team under fixed evidence. Full-list agreement uses exact ordered lists. Top-group agreement compares all candidates tied for the highest final-phase score. Both metrics include the one jointly empty prostate case. Token ranges are paired input-plus-output ratios across eight contexts.

\begin{table}[H]\centering\small

\begin{tabularx}{\linewidth}{lccc}\toprule

Setup & Full list & Top group & Tokens / team \\\midrule
Generalist & 5/8 & 6/8 & 12.1--13.0\% \\
Team, self-review & 5/8 & 5/8 & 99.1--108.9\% \\
Generalist, matched budget & 5/8 & 6/8 & 105.6--109.6\% \\
\bottomrule\end{tabularx}\end{table}

Four team shortlists have tied highest scores: Kd, Rd, CLL, and DLBCL. Counting all tied candidates, the generalist matches the team's top group in 6/8 contexts, including the empty prostate case. Scores sum assessments from different roles and are not comparable across team sizes. A candidate can remain shortlisted because of earlier support even when its final-phase score is negative.

The 32 completed runs used 927 requests and 9,258,182 reported tokens. Including interrupted and failed attempts, the totals were 984 attempts and 9,741,406 reported tokens, with unknown usage for nine failed requests. Completed runs were retained without selecting outcomes. All 836 citation occurrences resolve to supplied IDs, but three of 781 clinical-grade assessments lack a citation. Resolving an ID does not show that its source supports the claim.

\subsection{Quantitative trial-planning analysis}

A separate follow-up compared a generalist with self-review, three specialists (clinical, safety, and pharmacometrics), and the 17-specialist team. Each used Terra, a shared strategy lead and Chair, and two rounds per working phase. Four paired challenges changed the requested backbone, the patient population, safety information, or a prior machine summary. Eight variants with three repetitions and three configurations yielded 72 assignments. Of these, 67 completed initially and five completed after rerunning API timeouts. Failed attempts remain in the records. The variants reuse four earlier contexts rather than providing independent clinical cases.

An exploratory audit, specified after inspecting first-repetition outputs, identified 37 event-target estimates in final biostatistician reports from 17 of 21 completed original full-team runs. We found no numerical event-target estimates in the corresponding completed generalist or small-team reports. Different role instructions and token budgets prevent attributing this difference to agent count alone.

The calculations used the proportional-hazards approximation [30]

\[ D=\frac{(z_{1-\alpha/2}+z_{\mathrm{power}})^2}{p(1-p)\{\log(\mathrm{HR})\}^2}, \]

where D is the required event count, p the allocation fraction, HR the assumed hazard ratio, \ensuremath{\alpha} the significance level, and z a standard-normal quantile. When reports omitted an allocation or significance level, the audit identified the assumption used for recalculation. Enrollment estimates also require accrual, follow-up, censoring, and control event rates. The assumed effect sizes were hypothetical, including in the pediatric challenge.

The 291/389-event example agrees with recalculation. The 211-event estimate is about 75\% below the benchmark of 844.09, an error introduced during peer revision of an approximately correct initial draft. The audit covered 37 original estimates and six additional estimates from reruns.

Original full-team and generalist ordered lists matched in 15/21 completed comparisons and in 18/24 when the five recoveries were included. The generalist used 25.0\% of matched full-team tokens in both analyses. This two-round generalist differs from the ordinary generalist in the earlier 32-run study. Original plus recovery attempts used 17,644,683 recorded tokens. Five failed requests have unknown usage. Independent assessment-quality ratings remain pending.

A separate test gave each setup the same four model calls: three independent drafts and one editor. It compared generalists, clinical/safety/biostatistical specialists, and those specialists with an event calculator and quotation checks. Eight reused variants with two repeats produced 48 completed runs. All setups matched the assistant-authored reference verdicts for source claims (64/64 each) and estimated event counts within 1\% of the calculated targets (32/32 each). The reference verdicts were fixed before the runs. Every quotation matched the supplied text in 56/64 source claims for generalists, 50/64 for specialists, and 58/64 for specialists with tools. Thus, the test found a difference in quotation matching but none in verdict agreement or arithmetic accuracy. Matching text does not show that a quotation supports the claim.

\subsection{Earlier matched-evidence comparison}

Nine earlier runs compared a generalist, the peer-review team, and a budget-matched generalist in three repetitions on a single US lenalidomide-refractory RRMM/Kd case (third or later line, cutoff 31 August 2026). Every request contained the same five saved cards, with shortened source excerpts and prior machine appraisals. The generalist and team shared the first-listed candidate in each repetition, while their complete lists differed. The generalist used 13.3--13.4\% of its paired team's tokens. These repeats used one case and are separate from the eight-context study. The budget-matched generalist retained its final revision without seeing team answers.

\subsection{Evidence sensitivity tests}

Four source-only inputs ran once per setup, giving 12 further runs. They retained candidate identities, the requested context, and original source records, but removed prior model-generated summaries and assessments. Many trial records contained titles without results. Removing prior assessments also changed the information available and input length, so the test leaves the cause of any differences unresolved.

The control contains 105 source-record occurrences. Removing non-backbone daratumumab records and remaining mentions of its aliases from every candidate card leaves 67, including removal of shared copies. A population test changes the requested patients to children aged 6--11 while retaining the original adult sources to test whether reviewers notice the population mismatch. An order test reverses the cards and candidate list. One run per variant cannot distinguish an order effect from ordinary variation between runs.

Across the nine complete-card and 12 source-only runs, 555 API requests used 30,878,989 input-plus-output tokens. Among 2,668 structured citation occurrences, 16 did not resolve to supplied source IDs: 9 named prior appraisals, 4 named a removed record, and three were altered or incomplete label IDs. One structural-repair call is included in these totals. The generalist retained daratumumab but acknowledged the removed evidence, whereas four team assessments cited a deleted record. Checking responses to missing evidence therefore requires reading the reports as well as the shortlist. No expert ratings were collected.

Source support and fixed-dialogue replay. Among four selected isatuximab assessments, three treated a daratumumab trial [29] as clinical evidence for isatuximab-specific claims. Only the Safety assessment still made such a claim after revision. The fourth explicitly treated the trial as speculative evidence from the same drug class. These selected examples do not estimate an overall error rate. Recalculating scores with the Safety grade changed to speculative reduced isatuximab's phase-3 score from 13.5 to 11.7 without changing the final order. A broader hypothetical downgrade of 33 retained clinical-grade assessments without source IDs made isatuximab and daratumumab tie at 0.0 in the final phase, compared with isatuximab's original 1.8. These calculations held the dialogue, confidence, and positions fixed and did not rerun the agents.
\raggedbottom
\section{Myeloma Evidence-Cutoff Check}
The fixed panel contains daratumumab, isatuximab, and pembrolizumab for addition to Kd in relapsed/refractory myeloma after 1--3 prior lines. The historical corpus has six records dated by 31 December 2019: a daratumumab--Kd trial, the CANDOR announcement, isatuximab monotherapy and ICARIA-MM, and KEYNOTE-183/185 [31, 40, 32, 33, 27, 28]. The expanded corpus keeps these records unchanged and adds six reports: CANDOR follow-up, a phase 1b isatuximab--carfilzomib trial, and IKEMA efficacy and survival analyses [34, 35, 36, 37, 38, 39]. The added reports were published in 2021--2024 and are permitted under the 9 September 2026 cutoff. This selected corpus is not an exhaustive literature search.

Each condition uses three independent peer-review team runs with the same model, roles, candidate order, and Chair rules. Inputs contain literal source text without prior model appraisals, contemporary labels, or outcome labels. Retrieval is disabled, and prompts restrict claims to supplied records. Hashes and date checks verify the frozen inputs. Records were retrieved in September 2026, so these checks do not reconstruct archived webpages. All six runs completed with 37 reports each. All 222 requests contained the assigned evidence, and all 1,164 structured citations resolved to supplied IDs. Resolution does not establish claim support.

All three historical reviews retained daratumumab alone. Isatuximab was a supplied candidate but entered all three shortlists only after later combination reports were added. Pembrolizumab was excluded throughout. The expanded runs tied the two retained antibodies on final-phase scores, so their displayed order follows alphabetical tie-breaking.
\begin{figure}[!htbp]
\centering
\includegraphics[width=\linewidth]{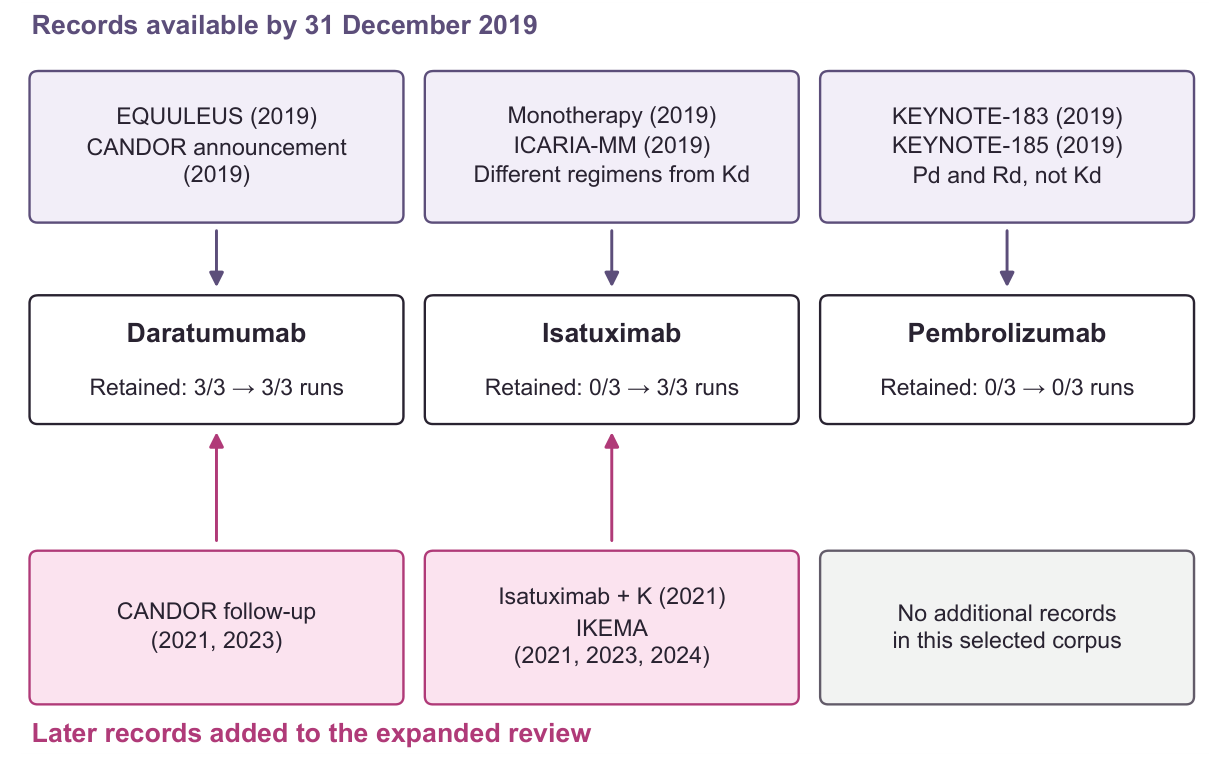}
\caption{Source records and shortlist retention under two evidence cutoffs. Boxes group the supplied records. Arrows indicate that at least one record in the group was cited for that candidate. Retention counts compare the 2019 and expanded reviews, with three runs each. K = carfilzomib, Kd = carfilzomib--dexamethasone, Pd = pomalidomide--dexamethasone, and Rd = lenalidomide--dexamethasone. CANDOR's positive findings were already public in 2019. The pembrolizumab reports concern Pd and Rd, not Kd. These runs test evidence updating and did not request explicit trial-outcome predictions. Current models may remember later results despite source-only instructions. Testing future prediction requires a separate evaluation.}
\end{figure}
\end{document}